\documentclass[10pt,twocolumn,letterpaper]{article}

\usepackage[pagenumbers]{cvpr}      

\usepackage{colortbl}

\usepackage{algorithm}
\usepackage{algpseudocode}
\usepackage{stfloats}
\usepackage[most]{tcolorbox}
\makeatletter
\renewcommand\fs@ruled{\def\@fs@cfont{\bfseries}\let\@fs@capt\floatc@ruled
  \def\@fs@pre{}%
  \def\@fs@post{}%
  \def\@fs@mid{\vskip3pt}%
  \let\@fs@iftopcapt\iftrue}
\makeatother
\renewcommand{\maketitlesupplementary}{%
   \newpage
   \twocolumn[
     \centering
     \Large
     \textbf{Appendix}\\
     \vspace{1.0em}
   ]
}
\floatstyle{ruled}
\restylefloat{algorithm}
\tcbset{
  tossalg/.style={
    enhanced,
    colback=black!4,
    colframe=black!55,
    boxrule=0.5pt,
    arc=1.5mm,
    left=8pt, right=8pt, top=6pt, bottom=6pt,
    before skip=5pt, after skip=5pt
  }
}

\definecolor{cvprblue}{rgb}{0.21,0.49,0.74}
\usepackage[pagebackref,breaklinks,colorlinks]{hyperref}
\hypersetup{
	colorlinks=true,
	linkcolor=red,
	filecolor=red,      
	urlcolor=magenta,
	citecolor=blue
}

\def\confName{CVPR}
\def\confYear{2027}

\title{TOSS: Test-Time On-Policy Self-Distillation for Continual Self-Improvement}

\author{Meng Lou\textsuperscript{1}
\and
Xilin Chen\textsuperscript{2}
\and
Yizhou Yu\textsuperscript{1}
\and
\textsuperscript{1}School of Computing and Data Science, The University of Hong Kong\\
\textsuperscript{2}Institute of Computing Technology, Chinese Academy of Sciences
\\
{\tt\small loumeng@connect.hku.hk}, {\tt\small xlchen@ict.ac.cn}, {\tt\small yizhouy@acm.org}
}

\begin{document}
\maketitle

\begin{abstract}
This paper introduces Continual Self-Improvement (CSI), where a large model keeps improving at test time on a stream of unlabeled tasks and is evaluated on every task once the latest task arrives.
Although existing Reinforcement Learning (RL) methods for Continual Learning (CL) and Test-Time Training (TTT) exhibit promising performance, the former consumes labels at every step, while the latter mainly focuses on single-task post-training.
Therefore, the core problem lies in how to self-generate accurate supervision on unlabeled continual data streams.
In this work, we propose TOSS, a \textbf{T}est-Time \textbf{O}n-Policy \textbf{S}elf-Di\textbf{s}tillation method.
The core idea is that we filter the confident rollouts into a panel of opinions, which is assigned as privileged information through a leave-one-out mechanism, while implementing two teachers that hold different knowledge.
The frozen teacher is the pre-trained base model, while a tracking teacher keeps changing along the task stream.
The student is trained towards the frozen distribution plus a bounded version of the difference between the two teachers.
Therefore, the supervision comes from both the general knowledge from pre-training and the task-specific knowledge from post-training.
We conduct extensive experiments on four representative Multi-modal Large Language Models (MLLMs) across nine datasets, with the unlabeled tasks built from seven challenging multi-modal datasets.
For instance, TOSS significantly improves the average accuracy over the base model by 4.01\% on Qwen3-VL-8B and 17.66\% on Qwen2.5-VL-3B.
After continual learning, TOSS also achieves leading performance on two out-of-distribution datasets.
These results demonstrate that our method achieves self-improvement on unlabeled continual streams. Code will be released at~\mbox{\url{https://github.com/LMMMEng/TOSS}}.
\end{abstract}

\begin{figure*}
\centering
\includegraphics[width=0.975\textwidth]{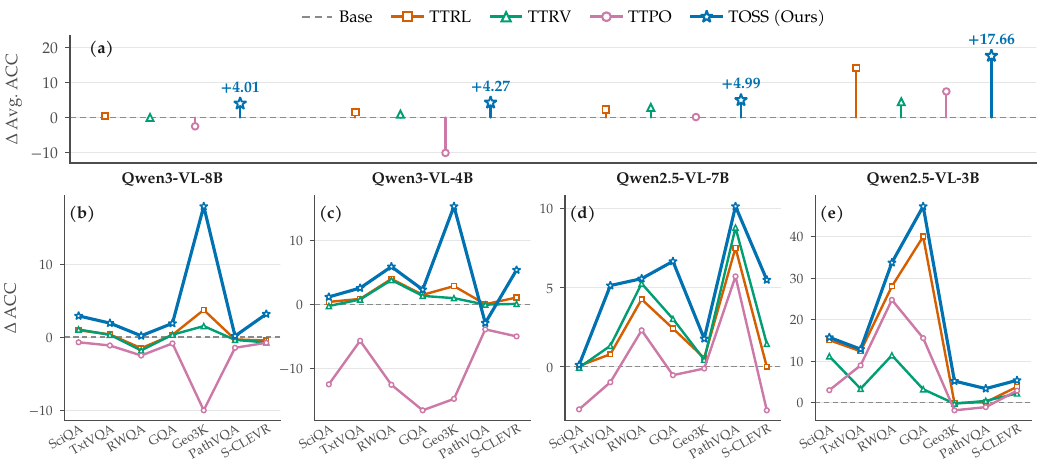}
\vspace{-3.23pt}
\caption{A comprehensive comparison of CSI on seven different multi-modal datasets, where each dataset represents one task. (a) Average accuracy gain over the base model after the whole task stream, where TOSS attains the largest gain on every model. (b)-(e) Per-task accuracy gain over the base for each MLLM. All values are averaged over three task orders. Base denotes the pre-trained model evaluated zero-shot without task-stream training.}
\label{fig:teaser}
\vspace{-14.14pt}
\end{figure*}
\vspace{-15pt}

\section{Introduction}
\label{sec:intro}
Recent advances in large AI models, from reasoning models like OpenAI-o1 \cite{jaech2024openai} and DeepSeek-R1 \cite{guo2025deepseekr1} to advanced multi-modal models such as GPT-6 and Claude-5, have pushed machine intelligence to an unprecedented level and sparked widespread interest in AI models that continually adapt to the real world~\cite{yin2024survey, 11267249, yao2023react}.
Large Language Models (LLMs) and Multi-modal LLMs (MLLMs) have accumulated a vast amount of knowledge during large-scale pre-training and post-training~\cite{11640952, wang2023large}, while the knowledge is generally frozen once training ends.
However, the real world is dynamic: multi-modal information in the form of interleaved text, images, and video arrives as a continuous stream, while the underlying tasks and data distributions keep evolving~\cite{gomes2017survey, zheng2025lifelong}.
Since new knowledge is created every day, a frozen AI model struggles to keep pace.
To this end, continual learning (CL)~\cite{wang2024comprehensive, delange2022continual} emerges as one of the most effective learning paradigms, allowing a model to continuously acquire new knowledge in a dynamically changing environment while preserving previously acquired knowledge.
In particular, recent works~\cite{lai2025rft, shenfeld2026razor} have shown that reinforcement learning (RL) is more capable for CL than supervised fine-tuning (SFT), since on-policy learning biases the optimization towards low-drift regions of the distribution, thereby making it more resilient to catastrophic forgetting.
\par
However, existing CL methods predominantly assume an annotated data stream: each sample in an incoming task requires a label.
In general, high-quality annotations are scarce in the real world, while acquiring dense annotations for a real-time data stream is difficult~\cite{ren2021survey, wang2021tent}.
On the other hand, Test-Time Training (TTT)~\cite{sun2020test, sun2024ttt, behrouz2024titans, akyurek2024surprising} has recently attracted increasing attention as a promising route to learning directly from unlabeled test data.
Specifically, TTT extracts the learning signal from the test set, i.e., the model updates its parameters during inference by seeking supervision from the statistical structure of the samples themselves.
Since supervision obtained this way is label-free by construction, TTT can take advantage of unlabeled data streams naturally.
Furthermore, recent works~\cite{zuo2025ttrl, singh2025ttrv, wang2026ttpo} that combine RL and TTT have demonstrated promising performance by self-generating the supervision signal from the outputs of the model itself, allowing LLMs to improve themselves without annotated samples.
However, despite achieving promising performance, these methods perform post-training based on TTT for a single task without exploring the continual learning setting.
Therefore, \textit{it remains an important and practical open problem to achieve the continual self-improvement of large AI models on unlabeled data streams}.
\par
This paper introduces Continual Self-Improvement (CSI), a setting that unifies TTT with CL.
Specifically, the large model performs rehearsal-free CL directly on unlabeled test sets, i.e., for each newly coming task, the model is required to construct its own supervision signals while having access to neither annotations nor previously seen samples.
After the current task stream ends, the evaluation is performed on all learned tasks.
Unlike CL or TTT alone, this setting is challenging in that it demands two capabilities at once: learning without labels, as TTT provides, and continually learning new tasks, as CL requires.
Our core motivation behind introducing this setting is to explore the self-improvement potential of AI models on streams of continually arriving tasks, while preserving the previously acquired knowledge.
\par
Although some previous TTT works~\cite{zuo2025ttrl, singh2025ttrv, wang2026ttpo} seem to adapt to CSI directly, the supervision generation of these methods mainly focuses on extracting the major agreement among the sampled answers~\cite{zuo2025ttrl}.
For instance, TTRL~\cite{zuo2025ttrl} samples multiple responses for an unlabeled question, takes a vote among them, and treats the majority answer as a pseudo-label, assigning a reward to the responses whose answers match it.
However, this design lets the model update itself continuously with the pseudo-labels generated by its own vote, which is prone to errors and repeats such errors on the unlabeled continual data stream.
Meanwhile, since the rehearsal-free setting requires that samples from previous tasks remain unseen during new task learning, low-quality supervision can hardly be corrected afterwards.
Consequently, \textit{how to continuously generate high-quality supervision for each newly arriving task, without labels, remains an open problem.}
\par
To address this problem, we propose TOSS, a \underline{T}est-Time \underline{O}n-Policy \underline{S}elf-Di\underline{s}tillation (OPSD) method for CSI.
The motivation behind building our method on OPSD is that distillation does not require pseudo-labels.
A vote-based method has to choose one answer out of the sampled ones, and the selection is only as reliable as the agreement behind it.
In contrast, distillation removes this step, since the supervision signal is set to the distillation target, a full next-token distribution that the model learns to match.
Meanwhile, OPSD requires a teacher that holds privileged information which the student cannot see.
The ground truth that usually serves as the privileged information is unavailable in our setting.
Therefore, we use the outputs of the model itself as the privileged information.
Specifically, for each input, the model generates multiple rollouts, each containing a Chain-of-Thought (CoT) and an answer, which are then filtered to retain confident responses only.
The privileged context of each rollout is built from the input together with other confident rollouts. In our method, there are two teachers.
The first is a frozen teacher, a copy of the pre-trained model, which holds a large amount of general knowledge from pre-training and anchors the distillation target to the knowledge the model had before the task stream.
The second is a tracking teacher, which keeps updated on the continual data stream and covers the specific knowledge across all learned tasks.
TOSS distills the student towards the frozen teacher's distribution plus a bounded portion of the difference between the two teachers, which enters the distillation target only where the model's own movement agrees with the response of the frozen model to the privileged information.
Since the student learns from a target built on a bounded shift instead of a selected answer, TOSS relies on neither a hard pseudo-label nor the agreement requirement of vote-based TTT methods.
\par
We comprehensively evaluate TOSS on four MLLMs from the Qwen3-VL and Qwen2.5-VL families across a seven-task multi-modal stream under the CSI protocol, where each task carries distinct characteristics.
As shown in Figure \ref{fig:teaser}, on Qwen3-VL-8B, TOSS improves the average accuracy by 4.01\% and raises Geometry3K by 17.92\% over the base model.
Compared with TTRL, the strongest baseline on this model, TOSS improves average accuracy by 3.58\%.
On the smaller Qwen2.5-VL-3B, TOSS improves average accuracy by 17.66\% over the base model and by 3.47\% over the strongest baseline, TTRL, with all gains averaged over three task orders.
\par
Overall, our contributions can be summarized in three aspects: (1) We introduce CSI, a setting that unifies TTT and CL on unlabeled task streams; (2) We propose TOSS, an OPSD method that generates supervision without annotations or pseudo-labels, by distilling the model towards a target formed by two teachers with different knowledge; (3) We conduct systematic experiments on diverse MLLMs and benchmarks, demonstrating that our method consistently outperforms other baselines.

\section{Related Work}
\textbf{Test-Time Training (TTT)} \cite{sun2020test} adapts a model on the unlabeled inputs it receives.
The original formulation turns each test sample into a self-supervised problem and updates the model before prediction.
A closely related line adapts normalization statistics, where Batch Norm adaptation \cite{schneider2020improving} replaces the statistics estimated on the training set with those of the test batch, while Tent \cite{wang2021tent} optimizes the normalization parameters by entropy minimization.
Many recent works have turned to combining TTT with reinforcement learning (RL), thereby improving the reasoning ability of models directly on unlabeled test sets.
For example, TTRL \cite{zuo2025ttrl} uses majority voting over sampled answers as the reward for Group Relative Policy Optimization (GRPO) \cite{shao2024deepseekmath}.
TTRV \cite{singh2025ttrv} extends this recipe to MLLMs with a frequency-based reward and an entropy regularizer.
TTPO \cite{wang2026ttpo} retains the disagreeing rollouts and optimizes an asymmetric objective with grouped reinforcement learning.
u-OPSD \cite{li2026uopsd} removes the need for ground truth in the teacher by using the rollout consensus as a privileged context for on-policy self-distillation.
\par
\noindent\textbf{Continual Learning (CL)} \cite{wang2024comprehensive, delange2022continual, zhou2024class} aims to enable a deep model to continuously acquire new knowledge without forgetting previously learned capacity.
A popular setting is adapter-based continual learning with supervised fine-tuning (SFT)~\cite{shi2025continual}, where each new task is equipped with a task-specific module, and a router or a task key selects the suitable one at inference time~\cite{he2023continual}.
CL-MoE \cite{huai2025clmoe} builds continual visual question answering on a dual momentum mixture-of-experts.
SAME \cite{xie2026same} addresses router drift and expert drift during continual multi-modal instruction tuning.
CaRE \cite{lou2026care} scales class-incremental CL to more than 300 tasks with a bi-level routing mixture-of-experts.
Although numerous SFT-based approaches have been developed for continual learning, some recent studies \cite{lai2025rft, shenfeld2026razor} have revealed that RL is naturally more resilient to catastrophic forgetting, since on-policy learning biases the optimization towards low-drift regions of the distribution while SFT can converge to solutions with arbitrary drift.
RaPO \cite{lou2026overcoming} further explores this property and shapes the reward with trajectory-level drift, thereby mitigating forgetting in visual continual learning.
\par
\noindent\textbf{On-Policy Self-Distillation (OPSD)} \cite{opdsurvey2026} trains a student model on its own rollouts with token-level supervision from a teacher model that additionally reads a privileged context.
Typically, the same model serves as both the student model and the teacher model, while the teacher model is injected with privileged information such as ground-truth solutions \cite{zhao2026selfdistilled}, expert demonstrations \cite{shenfeld2026sdft}, and verifiable environment feedback \cite{hubotter2026selfdistillation}.
Recent studies extend the privileged context to training-time information \cite{penaloza2026privileged} and explore OPSD at latent spaces \cite{zhang2026latent}.
\par
In this work, we explore a new setting termed Continual Self-Improvement (CSI), which combines TTT and CL.
We systematically evaluate representative TTT-based RL methods on seven diverse multi-modal tasks.
We further propose TOSS, a test-time OPSD method that consistently outperforms the base model and the strongest baseline across four MLLMs.

\section{Method}
\label{sec:method}
\subsection{Preliminaries}
\label{sec:prelim}
\begin{figure*}[t]
\centering
\includegraphics[width=0.925\textwidth,trim=0 2.4 0 4.6,clip]{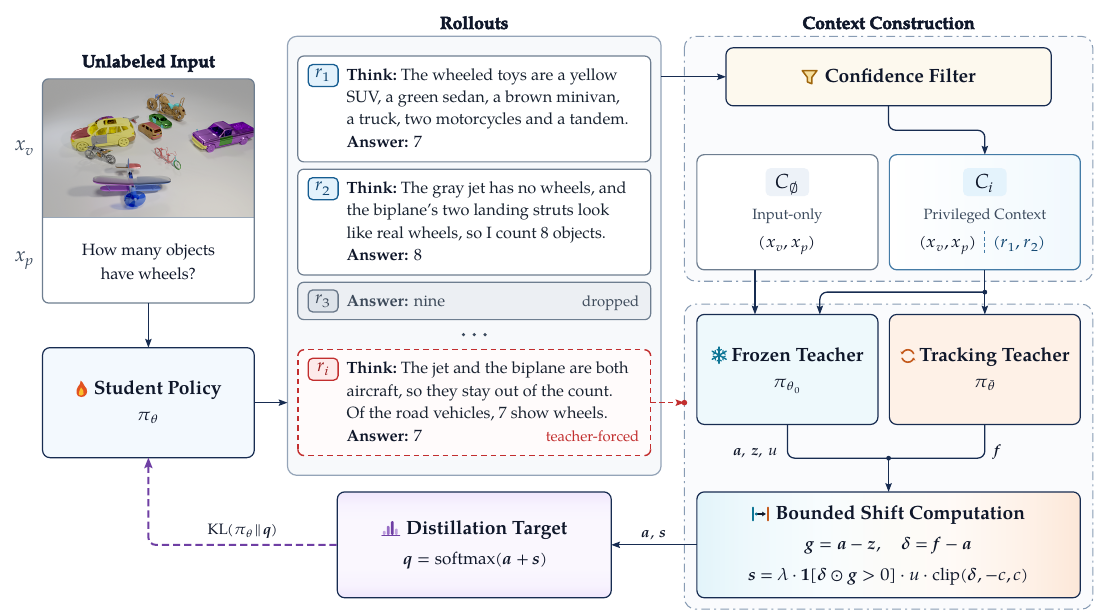}
\vspace{-1.88pt}
\caption{Overview of TOSS, illustrated at one task $t$ of the task stream. For an image-prompt input $x=(x_v,x_p)$, the student samples $N$ rollouts, each containing a CoT and an answer. The rollouts are filtered by confidence, and the retained ones form the privileged context $C_i$: it holds the input in one column and the CoT and the final answer of every retained opinion in the other, while the current rollout $r_i$ is left out of its own context and teacher-forced for prediction. Both teachers read $C_i$: the frozen teacher $\pi_{\theta_0}$ is a copy of the pre-trained base model and also reads the input-only context $C_\emptyset$, while the tracking teacher $\pi_{\bar\theta}$ changes along the task stream and is carried from the previous tasks. The outputs of the two teachers enter the bounded shift computation, which yields the distillation target.}
\label{fig:method}
\vspace{-14.14pt}
\end{figure*}
\textbf{Continual Self-Improvement (CSI).}
Let $\{\mathcal{D}_t\}_{t=1}^{T}$ denote the unlabeled test sets of a continual stream of $T$ tasks.
We assume the base model is an MLLM, and every input $x=(x_v,x_p)$ consists of an image $x_v$ and a textual prompt $x_p$.
Learning starts from a pre-trained base model with parameters $\theta_0$, and the model reaches parameters $\theta_t$ after training on task $t$, with $\pi_{\theta}$ denoting the policy with parameters $\theta$.
At task $t$, the model accesses only $\mathcal{D}_t$, since annotations are lacking and the data of earlier tasks is unavailable, which leaves the task stream label-free and rehearsal-free by construction.
After the latest task arrives, we evaluate the policy $\pi_{\theta_T}$ on the test sets of all tasks and compute the average accuracy.
During CSI, the only supervision is produced by the model.
Hence, the central design question is how to generate reliable supervision from its own rollouts while tasks arrive one after another.

\subsection{Test-Time On-Policy Self-Distillation}
\label{sec:toss}
\textbf{Overview.} As shown in Figure~\ref{fig:method}, TOSS trains the model on each task of an unlabeled continual stream, where a ground-truth annotation is lacking and the only information beyond the input is the output of the model.
TOSS generates supervision from this output by distillation, where the model being updated acts as the student and learns to match a target distribution produced by two teachers, a frozen teacher and a tracking teacher.
For each input, the student samples a group of rollouts.
Each rollout is then paired with its own panel, which holds the $k$ most confident of the remaining rollouts, where each retained rollout serves as one opinion for the current rollout.
This panel forms a privileged context since the two teachers have the privilege to access it during training, while the student does not read the rollouts generated by itself.
The frozen teacher is a copy of the pre-trained base model and anchors the target to pre-training knowledge, while the tracking teacher keeps updated on the task stream and carries the knowledge accumulated so far.
For each rollout, the distillation target consists of the frozen teacher's distribution plus a bounded portion of the difference between the two teachers, and this portion is admitted only where the movement of the tracking teacher agrees with the response of the frozen model to the same opinions.
\par
\noindent\textbf{Constructing the Privileged Context.} Since ground-truth annotations are lacking on an unlabeled task stream, the context for the teachers is built from the model's own rollouts.
For a given input $x$, the student $\pi_\theta$ samples $N$ rollouts $\{r_i\}_{i=1}^{N}$, where each rollout $r_i$ consists of a CoT followed by a final answer.
Then, the rollouts are filtered by confidence before they enter the context, because a rollout to which the student assigns low probability is likely wrong and can mislead the teachers that read it.
For each rollout $r_i$, we first drop the other rollouts whose CoT or final answer is empty and then retain the $k$ most confident of the remaining ones, forming the panel for $r_i$.
Specifically, the confidence of a rollout is the mean log-probability of its tokens generated by the student, i.e., $\frac{1}{L_i}\sum_{j=1}^{L_i}\log\pi_\theta(w_{i,j}\mid x,w_{i,<j})$, where $w_{i,j}$ is the $j$-th token of $r_i$, $L_i$ is the number of tokens in $r_i$, and $w_{i,<j}$ is the prefix that precedes $w_{i,j}$.
The opinions in the panel are then serialized into a textual context.
Figure~\ref{fig:method} shows an example: when two opinions are retained for $r_i$, the teachers read the original image $x_v$ and the prompt $x_p$, followed by the CoT and the final answer in each retained opinion, while $r_i$ is absent from this context.
Leaving $r_i$ out is essential, since a teacher that already saw the answer in $r_i$ would simply repeat it, and distilling towards that repetition would carry little new information.
The answers of the other rollouts stay in the context on purpose, since they record how the student answered the same input.
The distillation target is a distribution over the next tokens, instead of a selection among the answers.
Therefore, the panel acts as privileged information since the teachers observe it during training, while the student does not and is conditioned only on the input and its own prefix.
The opinions of the other rollouts reach the student only through the distillation target.
This design works like the discussion phase of a paper review process, where each reviewer reads the opinions that the other reviewers have written on the same submission before making the final assessment.
\par
\noindent\textbf{Frozen and Tracking Teachers.}
TOSS builds its distillation target from two teachers, where a teacher is a model that outputs a next-token distribution for the student to match.
The frozen teacher is a copy of the pre-trained base model $\pi_{\theta_0}$, whose distribution stays fixed for the entire task stream, independent of any update the student receives.
The tracking teacher $\pi_{\bar\theta}$ keeps updated on the task stream and lets the distillation target also reflect the knowledge accumulated so far.
The tracking teacher can be instantiated as an Exponential Moving Average (EMA) of the student or as the current student.
Taking the current student as this teacher makes the target chase every noisy gradient step, while the moving average smooths out the noise of single updates and performs better in our experiments (as discussed in Section~\ref{sec:ablation}).
In practice, we maintain $\pi_{\bar\theta}$ as the EMA of the student, updated after every optimizer step as $\pi_{\bar\theta}\leftarrow \alpha\,\pi_{\bar\theta}+(1-\alpha)\,\pi_{\theta}$, where $\alpha$ is the smoothing coefficient (e.g., $\alpha=0.99$).
Throughout the task stream, the tracking teacher enters each task with the knowledge learned in all previous tasks.
We denote the privileged context built for rollout $r_i$ by $C_i$, which holds the input followed by the CoT and the final answer of every opinion in its panel, and the input-only context by $C_\emptyset$.
Both teachers read the privileged context and predict the next token at every response position of a rollout, while only the frozen teacher also reads the input-only context.
On the two contexts, the frozen teacher gives
\begin{equation}
\boldsymbol{a}=\log\pi_{\theta_0}(\cdot\,|\,C_i,w_{i,<j}),\,
\boldsymbol{z}=\log\pi_{\theta_0}(\cdot\,|\,C_\emptyset,w_{i,<j}).
\label{eq:az}
\end{equation}
The difference $\boldsymbol{g}=\boldsymbol{a}-\boldsymbol{z}$ is the panel effect, a vector over the token vocabulary that indicates how strongly the opinions push each next token at this position.
This effect contrasts the frozen model's next-token distributions with and without the opinions on the same input, and reflects the contribution of the opinions alone.
Meanwhile, the tracking teacher reads the same privileged context, giving $\boldsymbol{f}=\log\pi_{\bar\theta}(\cdot\mid C_i,w_{i,<j})$.
Comparing the two teachers on the same privileged context gives the teacher difference $\boldsymbol{\delta}=\boldsymbol{f}-\boldsymbol{a}$, which indicates how far the model's distribution on the same opinions has moved from that of the pre-trained model.
This difference carries the knowledge learned in the current task together with that learned in the earlier tasks, because the two teachers share the context and differ only in weights.
Additionally, we introduce an uncertainty factor $u=1-\max_{v}\pi_{\theta_0}(v\mid C_\emptyset,w_{i,<j})$, computed from the frozen teacher without the privileged context.
This factor indicates where the opinions still have something to add.
\par

\begin{table*}[t]
\centering
\small
\setlength{\tabcolsep}{3pt}
\renewcommand{\arraystretch}{0.95}
\caption{Accuracy (\%) on the seven tasks after the model has been trained on the whole task stream.
Each block corresponds to one base model, where the Base row reports a single zero-shot evaluation of the pre-trained model under the same protocol.}
\vspace{-7.98pt}
\label{tab:main}
\begin{tabular}{llllllllll}
\toprule
Method & \multicolumn{1}{c}{ScienceQA} & \multicolumn{1}{c}{TextVQA} & \multicolumn{1}{c}{RealWorldQA} & \multicolumn{1}{c}{GQA} & \multicolumn{1}{c}{Geometry3K} & \multicolumn{1}{c}{PathVQA} & \multicolumn{1}{c}{Super-CLEVR} & \multicolumn{1}{c}{Average} & \multicolumn{1}{c}{Forgetting} \\
\midrule
\multicolumn{10}{l}{\textbf{Qwen3-VL-8B}} \\
Base & \multicolumn{1}{l}{92.07} & \multicolumn{1}{l}{66.60} & \multicolumn{1}{l}{71.11} & \multicolumn{1}{l}{54.95} & \multicolumn{1}{l}{40.93} & \multicolumn{1}{l}{33.03} & \multicolumn{1}{l}{35.83} & \multicolumn{1}{l}{56.36} & \multicolumn{1}{c}{---} \\
TTRL & \multicolumn{1}{l}{93.01\textsubscript{$\pm$0.05}} & \multicolumn{1}{l}{66.96\textsubscript{$\pm$0.34}} & \multicolumn{1}{l}{69.59\textsubscript{$\pm$0.42}} & \multicolumn{1}{l}{55.24\textsubscript{$\pm$0.13}} & \multicolumn{1}{l}{44.65\textsubscript{$\pm$1.09}} & \multicolumn{1}{l}{32.71\textsubscript{$\pm$0.32}} & \multicolumn{1}{l}{35.36\textsubscript{$\pm$1.39}} & \multicolumn{1}{l}{56.79\textsubscript{$\pm$0.22}} & \multicolumn{1}{l}{0.61\textsubscript{$\pm$0.12}} \\
TTRV & \multicolumn{1}{l}{93.11\textsubscript{$\pm$0.23}} & \multicolumn{1}{l}{66.91\textsubscript{$\pm$0.12}} & \multicolumn{1}{l}{69.28\textsubscript{$\pm$0.23}} & \multicolumn{1}{l}{55.27\textsubscript{$\pm$0.18}} & \multicolumn{1}{l}{42.43\textsubscript{$\pm$0.29}} & \multicolumn{1}{l}{32.64\textsubscript{$\pm$0.30}} & \multicolumn{1}{l}{35.10\textsubscript{$\pm$0.95}} & \multicolumn{1}{l}{56.39\textsubscript{$\pm$0.17}} & \multicolumn{1}{l}{0.54\textsubscript{$\pm$0.24}} \\
TTPO & \multicolumn{1}{l}{91.36\textsubscript{$\pm$0.57}} & \multicolumn{1}{l}{65.45\textsubscript{$\pm$0.67}} & \multicolumn{1}{l}{68.58\textsubscript{$\pm$1.40}} & \multicolumn{1}{l}{54.08\textsubscript{$\pm$0.44}} & \multicolumn{1}{l}{30.89\textsubscript{$\pm$4.66}} & \multicolumn{1}{l}{31.56\textsubscript{$\pm$0.67}} & \multicolumn{1}{l}{35.05\textsubscript{$\pm$0.78}} & \multicolumn{1}{l}{53.85\textsubscript{$\pm$0.95}} & \multicolumn{1}{l}{1.80\textsubscript{$\pm$0.65}} \\
\rowcolor[rgb]{ 0.8, 1, 1}\textbf{TOSS} & \multicolumn{1}{l}{$\mathbf{94.97}$\textsubscript{$\pm$0.10}} & \multicolumn{1}{l}{$\mathbf{68.51}$\textsubscript{$\pm$0.20}} & \multicolumn{1}{l}{$\mathbf{71.28}$\textsubscript{$\pm$0.27}} & \multicolumn{1}{l}{$\mathbf{56.83}$\textsubscript{$\pm$0.12}} & \multicolumn{1}{l}{$\mathbf{58.85}$\textsubscript{$\pm$0.53}} & \multicolumn{1}{l}{$\mathbf{33.17}$\textsubscript{$\pm$0.43}} & \multicolumn{1}{l}{$\mathbf{39.00}$\textsubscript{$\pm$1.10}} & \multicolumn{1}{l}{$\mathbf{60.37}$\textsubscript{$\pm$0.14}} & \multicolumn{1}{l}{$\mathbf{0.32}$\textsubscript{$\pm$0.35}} \\
\midrule
\multicolumn{10}{l}{\textbf{Qwen3-VL-4B}} \\
Base & \multicolumn{1}{l}{90.53} & \multicolumn{1}{l}{64.76} & \multicolumn{1}{l}{63.40} & \multicolumn{1}{l}{54.38} & \multicolumn{1}{l}{39.27} & \multicolumn{1}{l}{33.00} & \multicolumn{1}{l}{38.47} & \multicolumn{1}{l}{54.83} & \multicolumn{1}{c}{---} \\
TTRL & \multicolumn{1}{l}{90.94\textsubscript{$\pm$0.28}} & \multicolumn{1}{l}{65.64\textsubscript{$\pm$0.24}} & \multicolumn{1}{l}{67.41\textsubscript{$\pm$0.46}} & \multicolumn{1}{l}{55.90\textsubscript{$\pm$0.16}} & \multicolumn{1}{l}{42.15\textsubscript{$\pm$0.79}} & \multicolumn{1}{l}{\textbf{33.06}\textsubscript{$\pm$0.25}} & \multicolumn{1}{l}{39.56\textsubscript{$\pm$0.63}} & \multicolumn{1}{l}{56.38\textsubscript{$\pm$0.25}} & \multicolumn{1}{l}{\textbf{0.26}\textsubscript{$\pm$0.17}} \\
TTRV & \multicolumn{1}{l}{90.30\textsubscript{$\pm$0.30}} & \multicolumn{1}{l}{65.55\textsubscript{$\pm$0.41}} & \multicolumn{1}{l}{67.23\textsubscript{$\pm$0.38}} & \multicolumn{1}{l}{55.73\textsubscript{$\pm$0.44}} & \multicolumn{1}{l}{40.27\textsubscript{$\pm$0.93}} & \multicolumn{1}{l}{32.98\textsubscript{$\pm$0.07}} & \multicolumn{1}{l}{38.58\textsubscript{$\pm$1.67}} & \multicolumn{1}{l}{55.80\textsubscript{$\pm$0.27}} & \multicolumn{1}{l}{0.56\textsubscript{$\pm$0.13}} \\
TTPO & \multicolumn{1}{l}{78.05\textsubscript{$\pm$13.38}} & \multicolumn{1}{l}{59.09\textsubscript{$\pm$4.73}} & \multicolumn{1}{l}{50.85\textsubscript{$\pm$11.91}} & \multicolumn{1}{l}{37.84\textsubscript{$\pm$10.77}} & \multicolumn{1}{l}{24.51\textsubscript{$\pm$6.23}} & \multicolumn{1}{l}{29.12\textsubscript{$\pm$3.22}} & \multicolumn{1}{l}{33.49\textsubscript{$\pm$1.12}} & \multicolumn{1}{l}{44.71\textsubscript{$\pm$7.28}} & \multicolumn{1}{l}{8.82\textsubscript{$\pm$5.51}} \\
\rowcolor[rgb]{ 0.8, 1, 1}\textbf{TOSS} & \multicolumn{1}{l}{$\mathbf{91.72}$\textsubscript{$\pm$0.41}} & \multicolumn{1}{l}{$\mathbf{67.34}$\textsubscript{$\pm$0.55}} & \multicolumn{1}{l}{$\mathbf{69.32}$\textsubscript{$\pm$1.83}} & \multicolumn{1}{l}{$\mathbf{56.71}$\textsubscript{$\pm$0.28}} & \multicolumn{1}{l}{$\mathbf{54.63}$\textsubscript{$\pm$1.95}} & \multicolumn{1}{l}{30.11\textsubscript{$\pm$0.44}} & \multicolumn{1}{l}{$\mathbf{43.88}$\textsubscript{$\pm$0.39}} & \multicolumn{1}{l}{$\mathbf{59.10}$\textsubscript{$\pm$0.49}} & \multicolumn{1}{l}{0.36\textsubscript{$\pm$0.22}} \\
\midrule
\multicolumn{10}{l}{\textbf{Qwen2.5-VL-7B}} \\
Base & \multicolumn{1}{l}{90.68} & \multicolumn{1}{l}{62.90} & \multicolumn{1}{l}{59.61} & \multicolumn{1}{l}{47.26} & \multicolumn{1}{l}{39.60} & \multicolumn{1}{l}{21.66} & \multicolumn{1}{l}{40.97} & \multicolumn{1}{l}{51.81} & \multicolumn{1}{c}{---} \\
TTRL & \multicolumn{1}{l}{90.73\textsubscript{$\pm$0.30}} & \multicolumn{1}{l}{63.69\textsubscript{$\pm$0.68}} & \multicolumn{1}{l}{63.88\textsubscript{$\pm$0.99}} & \multicolumn{1}{l}{49.68\textsubscript{$\pm$0.22}} & \multicolumn{1}{l}{40.15\textsubscript{$\pm$0.63}} & \multicolumn{1}{l}{29.18\textsubscript{$\pm$0.38}} & \multicolumn{1}{l}{40.97\textsubscript{$\pm$1.89}} & \multicolumn{1}{l}{54.04\textsubscript{$\pm$0.32}} & \multicolumn{1}{l}{0.50\textsubscript{$\pm$0.37}} \\
TTRV & \multicolumn{1}{l}{90.63\textsubscript{$\pm$0.22}} & \multicolumn{1}{l}{64.23\textsubscript{$\pm$0.36}} & \multicolumn{1}{l}{64.88\textsubscript{$\pm$1.41}} & \multicolumn{1}{l}{50.29\textsubscript{$\pm$0.47}} & \multicolumn{1}{l}{40.05\textsubscript{$\pm$1.01}} & \multicolumn{1}{l}{30.47\textsubscript{$\pm$0.51}} & \multicolumn{1}{l}{42.42\textsubscript{$\pm$0.74}} & \multicolumn{1}{l}{54.71\textsubscript{$\pm$0.17}} & \multicolumn{1}{l}{0.53\textsubscript{$\pm$0.31}} \\
TTPO & \multicolumn{1}{l}{87.99\textsubscript{$\pm$2.54}} & \multicolumn{1}{l}{61.92\textsubscript{$\pm$0.75}} & \multicolumn{1}{l}{61.92\textsubscript{$\pm$1.02}} & \multicolumn{1}{l}{46.73\textsubscript{$\pm$1.04}} & \multicolumn{1}{l}{39.49\textsubscript{$\pm$0.82}} & \multicolumn{1}{l}{27.38\textsubscript{$\pm$0.33}} & \multicolumn{1}{l}{38.21\textsubscript{$\pm$1.80}} & \multicolumn{1}{l}{51.95\textsubscript{$\pm$1.01}} & \multicolumn{1}{l}{1.59\textsubscript{$\pm$0.47}} \\
\rowcolor[rgb]{ 0.8, 1, 1}\textbf{TOSS} & \multicolumn{1}{l}{$\mathbf{90.79}$\textsubscript{$\pm$1.18}} & \multicolumn{1}{l}{$\mathbf{68.04}$\textsubscript{$\pm$0.87}} & \multicolumn{1}{l}{$\mathbf{65.19}$\textsubscript{$\pm$0.08}} & \multicolumn{1}{l}{$\mathbf{53.93}$\textsubscript{$\pm$0.75}} & \multicolumn{1}{l}{$\mathbf{41.38}$\textsubscript{$\pm$0.95}} & \multicolumn{1}{l}{$\mathbf{31.81}$\textsubscript{$\pm$0.66}} & \multicolumn{1}{l}{$\mathbf{46.47}$\textsubscript{$\pm$0.91}} & \multicolumn{1}{l}{$\mathbf{56.80}$\textsubscript{$\pm$0.52}} & \multicolumn{1}{l}{$\mathbf{0.41}$\textsubscript{$\pm$0.21}} \\
\midrule
\multicolumn{10}{l}{\textbf{Qwen2.5-VL-3B}} \\
Base & \multicolumn{1}{l}{65.29} & \multicolumn{1}{l}{48.00} & \multicolumn{1}{l}{26.67} & \multicolumn{1}{l}{5.68} & \multicolumn{1}{l}{24.79} & \multicolumn{1}{l}{27.83} & \multicolumn{1}{l}{35.05} & \multicolumn{1}{l}{33.33} & \multicolumn{1}{c}{---} \\
TTRL & \multicolumn{1}{l}{80.35\textsubscript{$\pm$0.14}} & \multicolumn{1}{l}{60.38\textsubscript{$\pm$0.62}} & \multicolumn{1}{l}{54.68\textsubscript{$\pm$1.53}} & \multicolumn{1}{l}{45.66\textsubscript{$\pm$6.34}} & \multicolumn{1}{l}{24.68\textsubscript{$\pm$0.48}} & \multicolumn{1}{l}{27.96\textsubscript{$\pm$0.12}} & \multicolumn{1}{l}{38.89\textsubscript{$\pm$0.70}} & \multicolumn{1}{l}{47.52\textsubscript{$\pm$0.89}} & \multicolumn{1}{l}{\textbf{0.40}\textsubscript{$\pm$0.23}} \\
TTRV & \multicolumn{1}{l}{76.47\textsubscript{$\pm$0.96}} & \multicolumn{1}{l}{51.36\textsubscript{$\pm$1.58}} & \multicolumn{1}{l}{38.08\textsubscript{$\pm$3.21}} & \multicolumn{1}{l}{8.92\textsubscript{$\pm$1.63}} & \multicolumn{1}{l}{24.57\textsubscript{$\pm$1.67}} & \multicolumn{1}{l}{28.27\textsubscript{$\pm$0.29}} & \multicolumn{1}{l}{37.28\textsubscript{$\pm$0.71}} & \multicolumn{1}{l}{37.85\textsubscript{$\pm$0.62}} & \multicolumn{1}{l}{0.61\textsubscript{$\pm$0.70}} \\
TTPO & \multicolumn{1}{l}{68.30\textsubscript{$\pm$0.85}} & \multicolumn{1}{l}{56.99\textsubscript{$\pm$0.70}} & \multicolumn{1}{l}{51.42\textsubscript{$\pm$1.66}} & \multicolumn{1}{l}{21.24\textsubscript{$\pm$5.75}} & \multicolumn{1}{l}{22.96\textsubscript{$\pm$2.25}} & \multicolumn{1}{l}{26.76\textsubscript{$\pm$0.64}} & \multicolumn{1}{l}{37.95\textsubscript{$\pm$1.11}} & \multicolumn{1}{l}{40.80\textsubscript{$\pm$1.35}} & \multicolumn{1}{l}{1.91\textsubscript{$\pm$0.96}} \\
\rowcolor[rgb]{ 0.8, 1, 1}\textbf{TOSS} & \multicolumn{1}{l}{$\mathbf{81.03}$\textsubscript{$\pm$0.46}} & \multicolumn{1}{l}{$\mathbf{60.89}$\textsubscript{$\pm$0.46}} & \multicolumn{1}{l}{$\mathbf{60.39}$\textsubscript{$\pm$0.79}} & \multicolumn{1}{l}{$\mathbf{52.95}$\textsubscript{$\pm$0.32}} & \multicolumn{1}{l}{$\mathbf{30.00}$\textsubscript{$\pm$1.01}} & \multicolumn{1}{l}{$\mathbf{31.22}$\textsubscript{$\pm$0.20}} & \multicolumn{1}{l}{$\mathbf{40.45}$\textsubscript{$\pm$0.88}} & \multicolumn{1}{l}{$\mathbf{50.99}$\textsubscript{$\pm$0.19}} & \multicolumn{1}{l}{0.67\textsubscript{$\pm$0.41}} \\
\bottomrule
\end{tabular}
\vspace{-13.53pt}
\end{table*}

\noindent\textbf{Bounded Shift Target.} The tracking teacher moves with the student, and this movement creates a risk for the target.
If the whole difference between the two teachers entered the target as it is, the student would be pushed towards a direction that the tracking teacher has already taken, and the tracking teacher would move further along this direction after the next update.
In this way, a direction that the training itself created could reinforce itself from task to task, since the target would keep endorsing the model's own movement.
An unbounded difference can also let a few extreme tokens dominate the target.
Therefore, this difference is gated and bounded before it enters the target, as in Eq.~\eqref{eq:shift}:
\begin{equation}
\boldsymbol{s} = \lambda \cdot \mathbf{1}\left[\boldsymbol{\delta}\odot\boldsymbol{g}>0\right]\cdot u\cdot \mathrm{clip}\left(\boldsymbol{\delta},-c,c\right),
\label{eq:shift}
\end{equation}
where $\odot$ is the element-wise product over next-token log-probabilities, $\mathbf{1}[\cdot]$ is the direction gate, $\mathrm{clip}(\cdot,-c,c)$ bounds every log-probability residual within a symmetric radius $c$, $u$ is the uncertainty factor, $\lambda$ is the residual coefficient, and $\boldsymbol{s}$ is the bounded shift.

The direction gate keeps a residual only where the teacher difference $\boldsymbol{\delta}$ and the panel effect $\boldsymbol{g}$ agree in sign.
Specifically, the panel effect $\boldsymbol{g}$ keeps the weights fixed and varies the context, showing how the frozen model responds to the privileged context.
Meanwhile, the teacher difference $\boldsymbol{\delta}$ keeps the context fixed and varies the weights, measuring how far the model has moved on that same context.
Therefore, the knowledge learned from the task stream enters the distillation target through this term.
The agreement in sign means that moving from $\boldsymbol{a}$ towards $\boldsymbol{f}$ is also moving in the direction the opinions support.
Where the two point in opposite directions, the gate sets the shift to zero, and the target does not follow the tracking teacher at that token.
Additionally, the clip limits the size of each residual the gate maintains, following the same idea as the clipped update in GRPO~\cite{shao2024deepseekmath}, while the residual coefficient $\lambda$ controls the overall magnitude of the bounded shift.
The factor $u$ scales the admitted shift by the uncertainty of the frozen teacher without the privileged context, which lets the target move further where the model is undecided and keeps it close to the frozen distribution where the model is confident.
\par
\noindent\textbf{Distillation Target.} The distillation target combines the frozen teacher's distribution with the shift in Eq.~\eqref{eq:target}:
\begin{equation}
\boldsymbol{q} = \mathrm{softmax}\left(\boldsymbol{a}+\boldsymbol{s}\right),
\label{eq:target}
\end{equation}
where the softmax normalizes over the next-token vocabulary.
Since the clipped difference lies within $[-c,c]$ and $u\le 1$, each component of $\boldsymbol{a}+\boldsymbol{s}$ stays within $\lambda c$ of the frozen teacher's component, which keeps the target logits in a band around the frozen distribution.
The student is updated by distilling each of its own rollouts towards the distillation target built for that rollout, which is summarized in Eq.~\eqref{eq:loss}:
\begin{equation}
\mathcal{L} = \mathbb{E}\Bigg[\frac{1}{N}\sum_{i=1}^{N}\frac{1}{L_i}\sum_{j=1}^{L_i}\mathrm{KL}\left(\pi_\theta^{i,j}\,\|\,\boldsymbol{q}_{i,j}\right)\Bigg],
\label{eq:loss}
\end{equation}
where the expectation is over the input $x$ and the $N$ rollouts sampled from $\pi_\theta$, $r_i$ is the $i$-th rollout, $L_i$ counts the response tokens of $r_i$, $\pi_\theta^{i,j}$ denotes $\pi_\theta(\cdot\mid x,w_{i,<j})$ with $w_{i,<j}$ the response prefix, and $\boldsymbol{q}_{i,j}$ is the target built from $C_i$ at response position $j$.

\subsection{Discussions}
\label{sec:discussions}
In vote-based test-time RL methods~\cite{zuo2025ttrl, singh2025ttrv}, the reward of a rollout is its agreement with the other rollouts of the model being updated.
Voting scores each rollout against the other rollouts, as if each answer is graded by comparing it with the rest of the answers on the same sheet.
The model that computes this agreement is the model that receives the update.
Every gradient step changes the weights that produce the agreement scores of the next rollout.
On a single task, the drift stays limited, while across a continual stream it compounds, since the weights that produce the agreement scores for a new task have already been moved by the earlier tasks.
TOSS separates the two roles: the frozen teacher anchors the target to the pre-trained model and stays fixed for the whole task stream, while the tracking teacher contributes only the content of the update.
Consequently, the target can move as the student learns, while its frozen part stays where pre-training left it.
\par
On the other hand, a majority-vote method scores each rollout by whether its answer matches the vote, reducing the group of rollouts to a single hard pseudo-label.
The reasoning behind other answers is thrown away, while a rollout that disagrees contributes a negative signal, which thins out supervision exactly where the model is uncertain and the rollouts disagree most.
TOSS produces a distribution as the target, starting from the frozen teacher's distribution given the panel and adding a bounded shift to that distribution.
A rollout that disagrees with the majority still contributes its opinion to the context the teachers read, and the agreement requirement drops out of the objective.
The student learns how probability mass should spread over the next-token vocabulary instead of copying a selected answer.
A vote collapses the panel into one label, while the target keeps the uncertainty across the opinions.

\begin{table}[tbp]
\centering
\small
\renewcommand{\arraystretch}{0.91}
\caption{Results on the two OOD benchmarks that lie outside the continual task stream.}
\vspace{-7.98pt}
\label{tab:ood}
\begin{tabular}{lll}
\toprule
Method & \multicolumn{1}{c}{POPE} & \multicolumn{1}{c}{MME Perception} \\
\midrule
\multicolumn{3}{l}{\textbf{Qwen3-VL-8B}} \\
Base & \multicolumn{1}{l}{88.06} & \multicolumn{1}{l}{1672.8} \\
TTRL & \multicolumn{1}{l}{87.72\textsubscript{$\pm$0.27}} & \multicolumn{1}{l}{1680.7\textsubscript{$\pm$8.6}} \\
TTRV & \multicolumn{1}{l}{87.50\textsubscript{$\pm$0.41}} & \multicolumn{1}{l}{1677.0\textsubscript{$\pm$12.7}} \\
TTPO & \multicolumn{1}{l}{87.23\textsubscript{$\pm$0.30}} & \multicolumn{1}{l}{1657.1\textsubscript{$\pm$2.8}} \\
\rowcolor[rgb]{ 0.8, 1, 1}\textbf{TOSS} & \multicolumn{1}{l}{$\mathbf{87.79}$\textsubscript{$\pm$0.09}} & \multicolumn{1}{l}{$\mathbf{1688.1}$\textsubscript{$\pm$2.3}} \\
\midrule
\multicolumn{3}{l}{\textbf{Qwen3-VL-4B}} \\
Base & \multicolumn{1}{l}{88.39} & \multicolumn{1}{l}{1629.9} \\
TTRL & \multicolumn{1}{l}{88.21\textsubscript{$\pm$0.15}} & \multicolumn{1}{l}{1648.8\textsubscript{$\pm$9.5}} \\
TTRV & \multicolumn{1}{l}{88.52\textsubscript{$\pm$0.14}} & \multicolumn{1}{l}{\textbf{1664.4}\textsubscript{$\pm$11.6}} \\
TTPO & \multicolumn{1}{l}{86.43\textsubscript{$\pm$0.30}} & \multicolumn{1}{l}{1616.8\textsubscript{$\pm$10.1}} \\
\rowcolor[rgb]{ 0.8, 1, 1}\textbf{TOSS} & \multicolumn{1}{l}{$\mathbf{88.62}$\textsubscript{$\pm$0.33}} & \multicolumn{1}{l}{1608.2\textsubscript{$\pm$14.8}} \\
\midrule
\multicolumn{3}{l}{\textbf{Qwen2.5-VL-7B}} \\
Base & \multicolumn{1}{l}{83.72} & \multicolumn{1}{l}{1227.5} \\
TTRL & \multicolumn{1}{l}{84.33\textsubscript{$\pm$0.09}} & \multicolumn{1}{l}{1244.7\textsubscript{$\pm$24.0}} \\
TTRV & \multicolumn{1}{l}{83.98\textsubscript{$\pm$0.26}} & \multicolumn{1}{l}{1214.7\textsubscript{$\pm$48.2}} \\
TTPO & \multicolumn{1}{l}{83.57\textsubscript{$\pm$0.09}} & \multicolumn{1}{l}{943.2\textsubscript{$\pm$38.7}} \\
\rowcolor[rgb]{ 0.8, 1, 1}\textbf{TOSS} & \multicolumn{1}{l}{$\mathbf{86.16}$\textsubscript{$\pm$0.47}} & \multicolumn{1}{l}{$\mathbf{1644.7}$\textsubscript{$\pm$10.8}} \\
\midrule
\multicolumn{3}{l}{\textbf{Qwen2.5-VL-3B}} \\
Base & \multicolumn{1}{l}{81.79} & \multicolumn{1}{l}{1580.3} \\
TTRL & \multicolumn{1}{l}{81.82\textsubscript{$\pm$0.22}} & \multicolumn{1}{l}{\textbf{1600.6}\textsubscript{$\pm$9.5}} \\
TTRV & \multicolumn{1}{l}{82.47\textsubscript{$\pm$0.46}} & \multicolumn{1}{l}{1578.1\textsubscript{$\pm$9.9}} \\
TTPO & \multicolumn{1}{l}{82.04\textsubscript{$\pm$0.72}} & \multicolumn{1}{l}{1539.7\textsubscript{$\pm$28.7}} \\
\rowcolor[rgb]{ 0.8, 1, 1}\textbf{TOSS} & \multicolumn{1}{l}{$\mathbf{85.35}$\textsubscript{$\pm$0.48}} & \multicolumn{1}{l}{1544.0\textsubscript{$\pm$25.7}} \\
\bottomrule
\end{tabular}
\vspace{-13.53pt}
\end{table}

\section{Experiments}
\label{sec:exp}
\subsection{Experimental Setup}
\label{sec:setup}
\textbf{Settings.} We evaluate TOSS on a continual stream of seven multi-modal tasks, namely ScienceQA~\cite{lu2022scienceqa}, TextVQA~\cite{singh2019textvqa}, RealWorldQA, GQA~\cite{hudson2019gqa}, Geometry3K~\cite{lu2021intergps}, PathVQA~\cite{he2020pathvqa}, and Super-CLEVR~\cite{li2023superclevr}.
In practice, we adopt a 100-sample training protocol, where 100 unlabeled examples are randomly sampled from the test set of each task.
A similar protocol is used in recent RL-based post-training works~\cite{liu2025visualrft, tan2025reasonrft, he2026finer1}, since fine-tuning with RL requires only a small number of training samples.
Training on the full test sets is computationally prohibitive.
After the model has been trained on the latest task, we evaluate it on the full test set of every task and report the per-task accuracy, the average over the seven tasks, and the forgetting measure (lower is better).
To prevent performance bias from the task order, all results are reported as mean±std over three different random orders.
\par
\noindent\textbf{Baselines.} We compare TOSS with the zero-shot base model and three representative test-time RL methods, TTRL~\cite{zuo2025ttrl}, TTRV~\cite{singh2025ttrv}, and TTPO~\cite{wang2026ttpo}.
Each baseline follows the implementations of its original paper and is trained sequentially on the same multi-modal task stream.
\par
\noindent\textbf{Implementation Details.} All experiments run on 8 NVIDIA H100 GPUs and involve four representative MLLMs, namely Qwen3-VL-8B~\cite{bai2025qwen3vl}, Qwen3-VL-4B~\cite{bai2025qwen3vl}, Qwen2.5-VL-7B~\cite{bai2025qwen25vl}, and Qwen2.5-VL-3B~\cite{bai2025qwen25vl}.
We train each model for two epochs, since more training steps can lead to overfitting.
We set the number of rollouts to 16, the learning rate to $1\times10^{-6}$, and employ AdamW \cite{loshchilov2018decoupled} as the optimizer.
The remaining hyperparameters are specific to TOSS, with $\lambda=0.5$, $c=1.0$, $\alpha=0.99$, and $k=8$, as introduced in Section~\ref{sec:toss}.

\subsection{Main Results}
\label{sec:main}
As listed in Table~\ref{tab:main}, our TOSS achieves the best average accuracy on all four MLLMs on the seven-task multi-modal stream.
For example, on Qwen3-VL-8B, TOSS improves the average accuracy from 56.36\% to 60.37\% over the base model, and from 56.79\% to 60.37\% over the strongest baseline, TTRL.
On Qwen2.5-VL-3B, the gain over the base model is the largest among the four models, with the average accuracy rising from 33.33\% to 50.99\%.
Similar trends hold on Qwen3-VL-4B, where TOSS reaches 59.10\% against 56.38\% of TTRL.
On Qwen2.5-VL-7B, where TTRV is the stronger baseline, TOSS still reaches 56.80\% against 54.71\%.
Beyond the average accuracy, TOSS also delivers clear per-task gains across the four models.
On Qwen3-VL-8B, our method raises Geometry3K from 44.65\% to 58.85\% over TTRL, and on Qwen3-VL-4B the same benchmark rises from 42.15\% to 54.63\%.
On Qwen2.5-VL-7B, TOSS improves TextVQA from 63.69\% to 68.04\%, GQA from 49.68\% to 53.93\%, and Super-CLEVR from 40.97\% to 46.47\% over TTRL.
On Qwen2.5-VL-3B, the improvement spreads over most tasks, including GQA from 45.66\% to 52.95\% and RealWorldQA from 54.68\% to 60.39\%.
Against TTPO, TOSS raises the average accuracy by 4.85\% to 14.39\% across the four models.
Beyond accuracy, TOSS also attains the lowest Forgetting on Qwen3-VL-8B and Qwen2.5-VL-7B, while remaining comparable on Qwen3-VL-4B and Qwen2.5-VL-3B.
These results suggest that distilling towards a bounded shift provides more effective supervision than vote-based rewards when tasks arrive one after another.

\subsection{Out-of-Distribution Evaluations}
\label{sec:ood}
\noindent\textbf{Setup.} To examine whether the gains transfer beyond the task stream, we evaluate every model after the latest task on two benchmarks outside it, namely POPE~\cite{li2023pope} for object hallucination and the perception split of MME~\cite{fu2025mme}.
Both datasets can be regarded as out-of-distribution (OOD), since the model is not trained on them.
We report the accuracy on POPE and the perception score of MME, which follows the official aggregation with a maximum of 2,000, and all values are averaged over the same three task orders.
\par
\noindent\textbf{Results.} As listed in Table~\ref{tab:ood}, TOSS improves on all three baselines in POPE accuracy on all four MLLMs and achieves the best MME perception score on two of the four models.
On POPE, the gains over the strongest baseline reach 1.83\% on Qwen2.5-VL-7B and 2.88\% on Qwen2.5-VL-3B, while the two Qwen3-VL models stay close to saturation.
On MME perception, TOSS achieves the highest score on Qwen3-VL-8B and Qwen2.5-VL-7B, and leads all baselines by a wide margin on Qwen2.5-VL-7B.
Although TOSS lags slightly behind the baselines on MME perception for Qwen3-VL-4B and Qwen2.5-VL-3B, this may be because smaller models lose general knowledge from pre-training more easily during CSI, while our method still achieves performance comparable to the baselines.

\begin{table}[tbp]
\centering
\footnotesize
\setlength{\tabcolsep}{4pt}
\caption{Ablation studies on (a) the residual coefficient $\lambda$, (b) the tracking teacher, and (c) the panel construction.}
\label{tab:abl}
\begin{minipage}[t]{0.30\linewidth}
\centering
\begin{tabular}{lc}
\toprule
$\lambda$ & Accuracy \\
\midrule
0 & 57.07\textsubscript{$\pm$0.24} \\
0.25 & 59.53\textsubscript{$\pm$0.15} \\
\rowcolor[rgb]{ 0.8, 1, 1}0.5 & \textbf{60.37}\textsubscript{$\pm$0.14} \\
0.75 & 59.96\textsubscript{$\pm$0.19} \\
1.0 & 58.44\textsubscript{$\pm$0.26} \\
\bottomrule
\end{tabular}

(a)
\end{minipage}\hfill
\begin{minipage}[t]{0.30\linewidth}
\centering
\begin{tabular}{lc}
\toprule
$\alpha$ & Accuracy \\
\midrule
0 & 58.21\textsubscript{$\pm$0.31} \\
0.1 & 58.66\textsubscript{$\pm$0.27} \\
0.9 & 59.91\textsubscript{$\pm$0.13} \\
\rowcolor[rgb]{ 0.8, 1, 1}0.99 & \textbf{60.37}\textsubscript{$\pm$0.14} \\
0.999 & 57.26\textsubscript{$\pm$0.20} \\
\bottomrule
\end{tabular}

(b)
\end{minipage}\hfill
\begin{minipage}[t]{0.30\linewidth}
\centering
\begin{tabular}{lc}
\toprule
$k$ & Accuracy \\
\midrule
1 & 57.33\textsubscript{$\pm$0.27} \\
4 & 60.17\textsubscript{$\pm$0.16} \\
\rowcolor[rgb]{ 0.8, 1, 1}8 & \textbf{60.37}\textsubscript{$\pm$0.14} \\
all & 59.04\textsubscript{$\pm$0.23} \\
vote & 57.81\textsubscript{$\pm$0.28} \\
\bottomrule
\end{tabular}

(c)
\end{minipage}
\vspace{-13.53pt}
\end{table}

\subsection{Ablation Studies}
\label{sec:ablation}
\noindent\textbf{Setup.}
We conduct extensive ablation studies of TOSS to evaluate the impact of each core component.
Specifically, Qwen3-VL-8B is selected as the base model under the same protocol as Section~\ref{sec:setup}, where each variant changes exactly one hyperparameter of the full configuration and the rest stays fixed.
We report the average accuracy over the seven unlabeled tasks after the model has been trained on the whole task stream, and all results are averaged over three different task orders.
Due to the page limit, more experimental results are presented in the \hyperref[sec:suppl:algorithm]{Appendix}.
\par
\noindent\textbf{Impact of the Residual Coefficient $\lambda$.}
We investigate the effect of the residual coefficient $\lambda$ (as mentioned in Section~\ref{sec:toss}), which scales the bounded shift before it enters the distillation target.
A larger $\lambda$ lets the target deviate further from the frozen teacher's distribution.
In addition to the default $\lambda=0.5$, we test $\lambda=0$, 0.25, 0.75, and 1.0, respectively, where $\lambda=0$ removes the bounded shift entirely.
As shown in Table~\ref{tab:abl} (a), setting $\lambda=0$ attains 57.07\% on average, only 0.71\% above the base model.
Increasing $\lambda$ from 0.5 to 1.0 doubles the admitted magnitude of every residual and drops the average by 1.93\%, far less than removing the shift.
These results demonstrate the effect of our bounded shift, which obviously improves performance.
Hence, we set $\lambda=0.5$ in the main experiments.

\par
\noindent\textbf{Impact of the Tracking Teacher.}
We evaluate the impact of the smoothing coefficient of the tracking teacher, corresponding to the hyperparameter $\alpha$ introduced in Section~\ref{sec:toss}.
Taking the current student as this teacher corresponds to $\alpha=0$.
In addition to the default $\alpha=0.99$, we test $\alpha=0$, 0.1, 0.9, and 0.999, respectively.
As shown in Table~\ref{tab:abl} (b), setting $\alpha=0$ drops the average by 2.16\%, since the target then chases every noisy gradient step of the student.
Even the least smoothed choice, $\alpha=0.1$, stays 0.45\% above $\alpha=0$, and the average keeps rising towards the default $\alpha=0.99$.
At the other end, $\alpha=0.999$ lets the tracking teacher absorb only a small part of each update over the whole task stream, and the teacher difference $\boldsymbol{\delta}$ shrinks towards zero.
Overall, these results demonstrate the importance of a properly smoothed tracking teacher in our method.
\par
\noindent\textbf{Panel Construction.}
We investigate the effect of the panel construction, where the panel size $k$ decides how many of the most confident opinions enter the privileged context (as described in Section~\ref{sec:toss}).
Under $N=16$ rollouts with the leave-one-out rule, setting $k=$all retains all 15 opinions of the other rollouts.
In addition to the default $k=8$, we test $k=1$, 4, and all, respectively.
We further replace the retained opinions with the majority-vote answer of the group, inspired by TTRL~\cite{zuo2025ttrl}.
As shown in Table~\ref{tab:abl} (c), setting $k=1$ drops the average by 3.04\%.
The majority-vote variant drops the average by 2.56\%, since the voted answer severs the reasoning of the group from the context that the two teachers read.
Retaining every opinion without filtering drops the average by 1.33\%, indicating that losing the diversity of the group hurts far more than admitting the noisy opinions.
Setting $k=4$ comes within 0.20\% of the default, showing that the panel already approaches saturation at four opinions.
The panel construction therefore matters as much as the number of retained opinions.
Hence, we keep $k=8$ in the main experiments.

\section{Conclusion and Limitations}
This paper explores an important and practical problem, namely how to keep improving large models on unlabeled continual test data streams.
We introduce a new setting that combines TTT and CL, termed CSI.
To solve this problem, we propose TOSS, a test-time on-policy self-distillation method for CSI.
In practice, TOSS distills each rollout towards the frozen distribution plus a bounded shift, where the shift admits the update of the tracking teacher only when it agrees with the opinions of the other rollouts.
\par
Despite achieving promising results, this paper does have several limitations.
First, due to computational constraints, we cannot scale up to larger models and explore more model families.
Second, this paper only involves seven unlabeled multi-modal tasks, while real-world scenarios may involve far more tasks, and exploring more tasks is an important future direction.
Third, this paper mainly explores the self-improvement of the model itself on continual data streams, and combining harness engineering may also be a valuable direction.
Overall, we hope this work will stimulate further research on continual self-improvement with large AI models.

\vspace{2.5pt}
\pagebreak[4]

\appendix

\clearpage
\maketitlesupplementary
\setcounter{table}{0}
\renewcommand{\thetable}{\Alph{table}}
\renewcommand{\thefigure}{\Alph{figure}}

\section{Training Procedure of TOSS}
\label{sec:suppl:algorithm}
Algorithm~\ref{alg:toss} summarizes the training procedure of TOSS, as detailed in Section~\ref{sec:method}.
In this case, the tracking teacher is instantiated as the EMA of the student, while the batch size is omitted for simplicity.

\begin{algorithm*}[b]
\caption{Training procedure of TOSS on an unlabeled task stream.}
\label{alg:toss}
\begin{tcolorbox}[tossalg]
\begin{algorithmic}[1]
\Require unlabeled task stream $\{\mathcal{D}_t\}_{t=1}^{T}$, pre-trained parameters $\theta_0$, and hyperparameters $N,k,\lambda,c,\alpha,\eta,E$
\Ensure $\theta_T$
\State $\theta \leftarrow \theta_0$,\quad $\bar\theta \leftarrow \theta_0$
\For{$t = 1, \dots, T$}
  \State $\mathcal{S}_t \leftarrow$ unlabeled inputs sampled from $\mathcal{D}_t$
  \For{$e = 1, \dots, E$}
    \For{each $x=(x_v,x_p) \in \mathcal{S}_t$}
      \State $\{r_i\}_{i=1}^{N} \sim \pi_\theta(\cdot\mid x)$
      \Comment{CoT followed by a final answer}
      \For{$i = 1, \dots, N$}
        \State $M_i \leftarrow \{r_m \mid m \neq i\}$ with non-empty CoT and final answer
        \State $\mathrm{conf}(r_m) \leftarrow \frac{1}{L_m}\sum_{j=1}^{L_m}\log\pi_\theta(w_{m,j}\mid x,w_{m,<j})$
        \State $P_i \leftarrow \mathrm{TopK}(M_i, \mathrm{conf}, k)$
        \Comment{$k$ most confident opinions}
        \State $C_i \leftarrow \mathrm{serialize}(x, P_i)$
        \Comment{privileged context}
        \State $C_\emptyset \leftarrow x$
        \Comment{input-only context}
        \For{$j = 1, \dots, L_i$}
          \State $\boldsymbol{a} \leftarrow \log\pi_{\theta_0}(\cdot\mid C_i,w_{i,<j})$,\quad
          $\boldsymbol{z} \leftarrow \log\pi_{\theta_0}(\cdot\mid C_\emptyset,w_{i,<j})$
          \Comment{Eq.~\eqref{eq:az}}
          \State $\boldsymbol{g} \leftarrow \boldsymbol{a}-\boldsymbol{z}$,\quad
          $\boldsymbol{f} \leftarrow \log\pi_{\bar\theta}(\cdot\mid C_i,w_{i,<j})$,\quad
          $\boldsymbol{\delta} \leftarrow \boldsymbol{f}-\boldsymbol{a}$
          \State $u \leftarrow 1-\max_{v}\pi_{\theta_0}(v\mid C_\emptyset,w_{i,<j})$
          \State $\boldsymbol{s} \leftarrow \lambda\cdot
          \mathbf{1}[\boldsymbol{\delta}\odot\boldsymbol{g}>0]\cdot u\cdot
          \mathrm{clip}(\boldsymbol{\delta},-c,c)$
          \Comment{Eq.~\eqref{eq:shift}}
          \State $\boldsymbol{q}_{i,j} \leftarrow \mathrm{softmax}(\boldsymbol{a}+\boldsymbol{s})$
          \Comment{Eq.~\eqref{eq:target}}
        \EndFor
      \EndFor
      \State $\mathcal{L} \leftarrow \frac{1}{N}\sum_{i=1}^{N}\frac{1}{L_i}
      \sum_{j=1}^{L_i}\mathrm{KL}\big(\pi_\theta^{i,j}\,\|\,\boldsymbol{q}_{i,j}\big)$
      \Comment{Eq.~\eqref{eq:loss}, where the term of an empty response is omitted}
      \State $\theta \leftarrow \theta - \eta\nabla_\theta\mathcal{L}$
      \State $\bar\theta \leftarrow \alpha\,\bar\theta+(1-\alpha)\,\theta$
      \Comment{after every optimizer step}
    \EndFor
  \EndFor
\EndFor
\State \Return $\theta$
\end{algorithmic}
\end{tcolorbox}
\end{algorithm*}

\section{Effect of the Number of Training Samples}
\label{sec:suppl:shots}
In the main experiments, each method is trained on 100 unlabeled samples per task.
We further vary this number on Qwen3-VL-8B to examine whether the comparisons depend on the amount of unlabeled data available for each task.
In addition to the default 100 samples, we train every method on 20 and 4 randomly sampled unlabeled samples per task, respectively.
\begin{table*}[t]
\centering
\small
\setlength{\tabcolsep}{3pt}
\renewcommand{\arraystretch}{0.90}
\caption{Accuracy (\%) on the seven tasks after the model has been trained on the whole task stream, where Qwen3-VL-8B is trained with different numbers of unlabeled samples per task. All trained results are mean±std over three task orders, where a lower Forgetting is better.}
\label{tab:suppl:shots}
\vspace{-7.98pt}
\begin{tabular}{lccccccccc}
\toprule
Method & ScienceQA & TextVQA & RealWorldQA & GQA & Geometry3K & PathVQA & Super-CLEVR & Average & Forgetting \\
\midrule
Base & \multicolumn{1}{l}{92.07} & \multicolumn{1}{l}{66.60} & \multicolumn{1}{l}{71.11} & \multicolumn{1}{l}{54.95} & \multicolumn{1}{l}{40.93} & \multicolumn{1}{l}{33.03} & \multicolumn{1}{l}{35.83} & \multicolumn{1}{l}{56.36} & \multicolumn{1}{c}{---} \\
\midrule
\multicolumn{10}{l}{\textbf{100 Samples}} \\
TTRL & \multicolumn{1}{l}{93.01\textsubscript{$\pm$0.05}} & \multicolumn{1}{l}{66.96\textsubscript{$\pm$0.34}} & \multicolumn{1}{l}{69.59\textsubscript{$\pm$0.42}} & \multicolumn{1}{l}{55.24\textsubscript{$\pm$0.13}} & \multicolumn{1}{l}{44.65\textsubscript{$\pm$1.09}} & \multicolumn{1}{l}{32.71\textsubscript{$\pm$0.32}} & \multicolumn{1}{l}{35.36\textsubscript{$\pm$1.39}} & \multicolumn{1}{l}{56.79\textsubscript{$\pm$0.22}} & \multicolumn{1}{l}{0.61\textsubscript{$\pm$0.12}} \\
TTRV & \multicolumn{1}{l}{93.11\textsubscript{$\pm$0.23}} & \multicolumn{1}{l}{66.91\textsubscript{$\pm$0.12}} & \multicolumn{1}{l}{69.28\textsubscript{$\pm$0.23}} & \multicolumn{1}{l}{55.27\textsubscript{$\pm$0.18}} & \multicolumn{1}{l}{42.43\textsubscript{$\pm$0.29}} & \multicolumn{1}{l}{32.64\textsubscript{$\pm$0.30}} & \multicolumn{1}{l}{35.10\textsubscript{$\pm$0.95}} & \multicolumn{1}{l}{56.39\textsubscript{$\pm$0.17}} & \multicolumn{1}{l}{0.54\textsubscript{$\pm$0.24}} \\
TTPO & \multicolumn{1}{l}{91.36\textsubscript{$\pm$0.57}} & \multicolumn{1}{l}{65.45\textsubscript{$\pm$0.67}} & \multicolumn{1}{l}{68.58\textsubscript{$\pm$1.40}} & \multicolumn{1}{l}{54.08\textsubscript{$\pm$0.44}} & \multicolumn{1}{l}{30.89\textsubscript{$\pm$4.66}} & \multicolumn{1}{l}{31.56\textsubscript{$\pm$0.67}} & \multicolumn{1}{l}{35.05\textsubscript{$\pm$0.78}} & \multicolumn{1}{l}{53.85\textsubscript{$\pm$0.95}} & \multicolumn{1}{l}{1.80\textsubscript{$\pm$0.65}} \\
\rowcolor[rgb]{ 0.8, 1, 1}\textbf{TOSS} & \multicolumn{1}{l}{$\mathbf{94.97}$\textsubscript{$\pm$0.10}} & \multicolumn{1}{l}{$\mathbf{68.51}$\textsubscript{$\pm$0.20}} & \multicolumn{1}{l}{$\mathbf{71.28}$\textsubscript{$\pm$0.27}} & \multicolumn{1}{l}{$\mathbf{56.83}$\textsubscript{$\pm$0.12}} & \multicolumn{1}{l}{$\mathbf{58.85}$\textsubscript{$\pm$0.53}} & \multicolumn{1}{l}{$\mathbf{33.17}$\textsubscript{$\pm$0.43}} & \multicolumn{1}{l}{$\mathbf{39.00}$\textsubscript{$\pm$1.10}} & \multicolumn{1}{l}{$\mathbf{60.37}$\textsubscript{$\pm$0.14}} & \multicolumn{1}{l}{$\mathbf{0.32}$\textsubscript{$\pm$0.35}} \\
\midrule
\multicolumn{10}{l}{\textbf{20 Samples}} \\
TTRL & \multicolumn{1}{l}{92.55\textsubscript{$\pm$0.07}} & \multicolumn{1}{l}{66.54\textsubscript{$\pm$0.30}} & \multicolumn{1}{l}{69.55\textsubscript{$\pm$0.38}} & \multicolumn{1}{l}{54.65\textsubscript{$\pm$0.15}} & \multicolumn{1}{l}{44.33\textsubscript{$\pm$0.95}} & \multicolumn{1}{l}{31.77\textsubscript{$\pm$0.28}} & \multicolumn{1}{l}{36.21\textsubscript{$\pm$1.20}} & \multicolumn{1}{l}{56.51\textsubscript{$\pm$0.23}} & \multicolumn{1}{l}{0.94\textsubscript{$\pm$0.13}} \\
TTRV & \multicolumn{1}{l}{91.92\textsubscript{$\pm$0.20}} & \multicolumn{1}{l}{67.22\textsubscript{$\pm$0.15}} & \multicolumn{1}{l}{68.45\textsubscript{$\pm$0.25}} & \multicolumn{1}{l}{55.22\textsubscript{$\pm$0.20}} & \multicolumn{1}{l}{41.03\textsubscript{$\pm$0.35}} & \multicolumn{1}{l}{32.35\textsubscript{$\pm$0.27}} & \multicolumn{1}{l}{35.68\textsubscript{$\pm$0.85}} & \multicolumn{1}{l}{55.98\textsubscript{$\pm$0.17}} & \multicolumn{1}{l}{1.19\textsubscript{$\pm$0.24}} \\
TTPO & \multicolumn{1}{l}{91.24\textsubscript{$\pm$0.62}} & \multicolumn{1}{l}{65.12\textsubscript{$\pm$0.71}} & \multicolumn{1}{l}{68.05\textsubscript{$\pm$1.50}} & \multicolumn{1}{l}{53.92\textsubscript{$\pm$0.49}} & \multicolumn{1}{l}{29.47\textsubscript{$\pm$4.21}} & \multicolumn{1}{l}{31.28\textsubscript{$\pm$0.64}} & \multicolumn{1}{l}{34.76\textsubscript{$\pm$0.92}} & \multicolumn{1}{l}{53.41\textsubscript{$\pm$0.98}} & \multicolumn{1}{l}{2.40\textsubscript{$\pm$0.67}} \\
\rowcolor[rgb]{ 0.8, 1, 1}\textbf{TOSS} & \multicolumn{1}{l}{$\mathbf{95.49}$\textsubscript{$\pm$0.12}} & \multicolumn{1}{l}{$\mathbf{68.22}$\textsubscript{$\pm$0.18}} & \multicolumn{1}{l}{$\mathbf{71.96}$\textsubscript{$\pm$0.30}} & \multicolumn{1}{l}{$\mathbf{56.97}$\textsubscript{$\pm$0.14}} & \multicolumn{1}{l}{$\mathbf{56.23}$\textsubscript{$\pm$0.45}} & \multicolumn{1}{l}{$\mathbf{33.24}$\textsubscript{$\pm$0.35}} & \multicolumn{1}{l}{$\mathbf{40.05}$\textsubscript{$\pm$0.95}} & \multicolumn{1}{l}{$\mathbf{60.31}$\textsubscript{$\pm$0.15}} & \multicolumn{1}{l}{$\mathbf{0.57}$\textsubscript{$\pm$0.37}} \\
\midrule
\multicolumn{10}{l}{\textbf{4 Samples}} \\
TTRL & \multicolumn{1}{l}{92.84\textsubscript{$\pm$0.09}} & \multicolumn{1}{l}{66.40\textsubscript{$\pm$0.19}} & \multicolumn{1}{l}{\textbf{70.92}\textsubscript{$\pm$0.20}} & \multicolumn{1}{l}{54.98\textsubscript{$\pm$0.11}} & \multicolumn{1}{l}{45.83\textsubscript{$\pm$0.75}} & \multicolumn{1}{l}{32.45\textsubscript{$\pm$0.24}} & \multicolumn{1}{l}{36.47\textsubscript{$\pm$0.85}} & \multicolumn{1}{l}{57.13\textsubscript{$\pm$0.20}} & \multicolumn{1}{l}{\textbf{0.46}\textsubscript{$\pm$0.12}} \\
TTRV & \multicolumn{1}{l}{92.04\textsubscript{$\pm$0.18}} & \multicolumn{1}{l}{67.57\textsubscript{$\pm$0.22}} & \multicolumn{1}{l}{67.97\textsubscript{$\pm$0.35}} & \multicolumn{1}{l}{55.11\textsubscript{$\pm$0.15}} & \multicolumn{1}{l}{40.00\textsubscript{$\pm$0.40}} & \multicolumn{1}{l}{\textbf{32.79}\textsubscript{$\pm$0.25}} & \multicolumn{1}{l}{34.73\textsubscript{$\pm$0.90}} & \multicolumn{1}{l}{55.74\textsubscript{$\pm$0.18}} & \multicolumn{1}{l}{1.14\textsubscript{$\pm$0.26}} \\
TTPO & \multicolumn{1}{l}{91.05\textsubscript{$\pm$0.58}} & \multicolumn{1}{l}{64.83\textsubscript{$\pm$0.75}} & \multicolumn{1}{l}{67.42\textsubscript{$\pm$1.55}} & \multicolumn{1}{l}{54.02\textsubscript{$\pm$0.52}} & \multicolumn{1}{l}{28.64\textsubscript{$\pm$4.85}} & \multicolumn{1}{l}{31.05\textsubscript{$\pm$0.70}} & \multicolumn{1}{l}{34.52\textsubscript{$\pm$0.96}} & \multicolumn{1}{l}{53.08\textsubscript{$\pm$1.05}} & \multicolumn{1}{l}{2.45\textsubscript{$\pm$0.72}} \\
\rowcolor[rgb]{ 0.8, 1, 1}\textbf{TOSS} & \multicolumn{1}{l}{$\mathbf{93.67}$\textsubscript{$\pm$0.24}} & \multicolumn{1}{l}{$\mathbf{68.11}$\textsubscript{$\pm$0.21}} & \multicolumn{1}{l}{69.47\textsubscript{$\pm$0.33}} & \multicolumn{1}{l}{$\mathbf{55.80}$\textsubscript{$\pm$0.13}} & \multicolumn{1}{l}{$\mathbf{54.84}$\textsubscript{$\pm$0.60}} & \multicolumn{1}{l}{32.73\textsubscript{$\pm$0.40}} & \multicolumn{1}{l}{$\mathbf{40.49}$\textsubscript{$\pm$1.00}} & \multicolumn{1}{l}{$\mathbf{59.30}$\textsubscript{$\pm$0.17}} & \multicolumn{1}{l}{1.17\textsubscript{$\pm$0.42}} \\
\bottomrule
\end{tabular}
\vspace{-13.53pt}
\end{table*}
\par
As shown in Table~\ref{tab:suppl:shots}, the average accuracy changes very little with the number of training samples, holding for every method.
Across the three sample sizes, the average accuracy moves by 1.07\% for TOSS, 0.62\% for TTRL, 0.65\% for TTRV, and 0.77\% for TTPO, with the ranking of the methods identical in all three settings.
This behavior is consistent with recent RL-based post-training works~\cite{liu2025visualrft, tan2025reasonrft, he2026finer1}.
Overall, TOSS is the best-performing method across different numbers of training samples. The margin over the strongest baseline stays above 2\% at every sample size, with 3.58\% at 100 samples, 3.80\% at 20 samples, and 2.17\% at 4 samples.
\par
We further evaluate the two benchmarks outside the continual task stream, namely POPE~\cite{li2023pope} and the perception split of MME~\cite{fu2025mme}, under the same three shot counts, following the protocol of Section~\ref{sec:ood}.
As shown in Table~\ref{tab:suppl:ood}, every trained model stays within 1.2\% of the base accuracy on POPE at all three shot counts.
On MME, every trained model deviates only mildly from the perception score of the base model at the two reduced shot counts. TOSS achieves the leading performance at both 100 and 4 samples, while remaining comparable with TTRV at 20 samples.
The behavior outside the task stream follows the same pattern, changing little with the number of training samples.
\par
Overall, the above results demonstrate that our method is not sensitive to the number of training samples, achieving the leading performance even with only four samples per task.
This is important in real-world applications, where each arriving task may provide only a few unlabeled samples.

\section{Effect of the Direction Gate}
\label{sec:suppl:gate}
\begin{table}[t]
\centering
\small
\setlength{\tabcolsep}{7pt}
\renewcommand{\arraystretch}{0.90}
\caption{Results of Qwen3-VL-8B on the two OOD benchmarks that lie outside the continual task stream, evaluated after CSI with different numbers of unlabeled training samples per task.}
\label{tab:suppl:ood}
\vspace{-7.98pt}
\begin{tabular}{llll}
\toprule
Method & \multicolumn{1}{c}{100} & \multicolumn{1}{c}{20} & \multicolumn{1}{c}{4} \\
\midrule
\multicolumn{4}{l}{\textbf{POPE}} \\
Base & \multicolumn{1}{l}{88.06} & & \\
TTRL & 87.72\textsubscript{$\pm$0.27} & 87.15\textsubscript{$\pm$0.31} & 87.65\textsubscript{$\pm$0.38} \\
TTRV & 87.50\textsubscript{$\pm$0.41} & 87.36\textsubscript{$\pm$0.45} & 87.19\textsubscript{$\pm$0.52} \\
TTPO & 87.23\textsubscript{$\pm$0.30} & 87.04\textsubscript{$\pm$0.36} & 86.94\textsubscript{$\pm$0.44} \\
\rowcolor[rgb]{ 0.8, 1, 1}\textbf{TOSS} & $\mathbf{87.79}$\textsubscript{$\pm$0.09} & $\mathbf{87.45}$\textsubscript{$\pm$0.15} & $\mathbf{87.74}$\textsubscript{$\pm$0.21} \\
\midrule
\multicolumn{4}{l}{\textbf{MME Perception}} \\
Base & \multicolumn{1}{l}{1672.8} & & \\
TTRL & 1680.7\textsubscript{$\pm$8.6} & 1666.8\textsubscript{$\pm$9.8} & 1694.3\textsubscript{$\pm$11.2} \\
TTRV & 1677.0\textsubscript{$\pm$12.7} & \textbf{1690.8}\textsubscript{$\pm$12.4} & 1665.3\textsubscript{$\pm$15.0} \\
TTPO & 1657.1\textsubscript{$\pm$2.8} & 1653.4\textsubscript{$\pm$4.0} & 1651.9\textsubscript{$\pm$4.7} \\
\rowcolor[rgb]{ 0.8, 1, 1}\textbf{TOSS} & $\mathbf{1688.1}$\textsubscript{$\pm$2.3} & 1682.1\textsubscript{$\pm$3.6} & $\mathbf{1694.8}$\textsubscript{$\pm$4.8} \\
\bottomrule
\end{tabular}
\vspace{-13.53pt}
\end{table}
The direction gate in Eq.~\eqref{eq:shift} keeps the residual at a token only where the teacher difference $\boldsymbol{\delta}$ and the panel effect $\boldsymbol{g}$ agree in sign.
When the two quantities disagree, the gate sets the residual to zero, stopping the target from following the tracking teacher at that token.
To examine the effect of the direction gate on performance, we design four variants, where each variant changes only the gate and follows the protocol of Section~\ref{sec:ablation}.
1) The removed variant admits the residual on every token, which measures the contribution of the gate.
2) The random variant admits a random subset of tokens, matching the number of admitted tokens to the original gate in each optimizer step, which separates the choice of tokens from the number of admitted tokens.
3) The reversed variant keeps the residual on the tokens where $\boldsymbol{\delta}$ and $\boldsymbol{g}$ agree, and applies a half-magnitude residual with the opposite sign on the tokens where the two disagree, which examines whether a rejected token should be corrected towards the opinions.
4) The soft variant replaces the binary gate with the weight $\max(0,\tanh(\rho))$, where $\rho$ is the product $\boldsymbol{\delta}\odot\boldsymbol{g}$ divided by the root-mean-square of this product over the next-token vocabulary.
The normalization gives $\rho$ a typical size of one, and $\max(0,\tanh(\rho))$ maps $\rho$ to a weight in $[0,1)$.
The weight stays small for a weak agreement and approaches one only on tokens far above the typical size.
The outer maximum assigns zero to every disagreement token, reweighting only the agreement tokens.
This variant asks whether the magnitude of the agreement adds information beyond the sign.
\par
The random variant reaches 56.83\% against 60.37\% for the default, with the averages differing by 3.54\%.
Admitting every residual, the removed variant attains 56.63\%, 0.20\% below the random variant, a gap well within the reported deviations.
The removed average also lies within 0.27\% of the pre-trained base model reported in Table~\ref{tab:main}.
Therefore, the direction gate is important for performance. The above two gate variants may have a negative impact on the learning ability of the model, resulting in a clear performance drop relative to our default setting.
For each token, the gate compares two changes that share a common origin.
The panel effect $\boldsymbol{g}$ varies the context while the weights stay fixed, reporting how the opinions move the frozen model's next-token distribution.
The teacher difference $\boldsymbol{\delta}$ varies the weights while the context stays fixed, reporting how far training on the task stream has moved the model's distribution given those opinions.
Where $\boldsymbol{\delta}$ and $\boldsymbol{g}$ agree, a residual along $\boldsymbol{\delta}$ moves the target in the direction in which the opinions raise the frozen model's log-probability of that token.
Where $\boldsymbol{\delta}$ and $\boldsymbol{g}$ disagree, the same residual moves the target against this direction.
A residual that enters the target reaches the student through the update in Eq.~\eqref{eq:loss} and returns in the tracking teacher, entering the weights that produce $\boldsymbol{\delta}$ at later steps.
On the agreement tokens, the loop amplifies a movement in the direction that the opinions raise the frozen model's log-probability, while on the disagreement tokens, it amplifies the opposite movement.
\par
As shown in Table~\ref{tab:suppl:gate}, the reversed variant attains 58.89\%, which is 1.48\% below the default.
Correcting towards the opinions on the disagreement tokens performs worse than leaving these tokens unchanged, which shows that a disagreement does not mean that the tracking teacher has moved in the wrong direction.
The removed variant acts on the same disagreement tokens, where it applies the full residual along $\boldsymbol{\delta}$ instead of dropping the residual.
Comparing the three treatments on the same tokens, leaving the token unchanged outperforms the half-magnitude correction, which in turn outperforms the full residual along $\boldsymbol{\delta}$.
Hence, the gate leaves the token unchanged wherever the two quantities disagree.
\begin{table}[t]
\centering
\small
\setlength{\tabcolsep}{6pt}
\renewcommand{\arraystretch}{0.90}
\caption{Ablation study on the direction gate with Qwen3-VL-8B, where each variant changes only the gate.}
\label{tab:suppl:gate}
\vspace{-7.98pt}
\begin{tabular}{lc}
\toprule
Gate & Accuracy \\
\midrule
Removed & 56.63\textsubscript{$\pm$0.34} \\
Random & 56.83\textsubscript{$\pm$0.33} \\
Reversed & 58.89\textsubscript{$\pm$0.24} \\
Soft & 60.13\textsubscript{$\pm$0.17} \\
\rowcolor[rgb]{ 0.8, 1, 1}\textbf{Binary (default)} & \textbf{60.37}\textsubscript{$\pm$0.14} \\
\bottomrule
\end{tabular}
\vspace{-13.53pt}
\end{table}
\par
The soft variant attains 60.13\%, within 0.24\% of the binary gate.
The binary gate uses only the two ends of this interval, zero and one.
One factor of the product comes from a change of context, the other from a change of weights, with the sign being the part that the two factors share.
Since weighting the agreement by the magnitude of the product adds no clear gain on top of this shared part, we keep the binary gate in the main experiments.

{
    \small
    \bibliographystyle{ieeenat_fullname}
    \bibliography{ref}
}


\end{document}